# Chatting with the Earth: Seismic Data Processing via Multimodal Time-Series Language Models

Salvador E. Blanco*[1, 2], Jingxiao Liu[3,4], S. Mostafa Mousavi[2]
[1]Rice University, Department of Earth, Environmental and Planetary Sciences
[2]Harvard University, Department of Earth and Planetary Sciences
[3]Nanyang Technological University, Department of Civil and Environmental Engineering
*Corresponding Author: seb15@rice.edu (0009-0001-5160-5670)

## Abstract

Recent advances in Large Language Models (LLMs) have opened transformative opportunities in the geosciences, yet their ability to natively process and reason over continuous temporal waveforms remains a critical modality bottleneck. We extend OpenTSLM, a tokenized time-series language model, and demonstrate its use for end-to-end seismic data processing and source parameter estimation. By treating patched, three-component continuous physical waveforms as multimodal tokens, we align raw seismograms with the latent semantic space of a pre-trained LLaMa 3.2 1B parameter backbone. Under a parameter-efficient fine-tuning (PEFT) framework using Low-Rank Adaptation (LoRA) adapters, the model achieves 99.8% accuracy in event classification, alongside high-precision temporal phase picking (P-wave Mean Absolute Error of 0.067 s) and accurate earthquake magnitude estimation. Crucially, we leverage the model's inherent Chain-of-Thought (CoT) reasoning to generate natural language rationales alongside numerical predictions, reducing borderline classification errors by 52.2%. Finally, we illustrate the practical applicability of these linguistically derived picks in a preliminary proof-of-concept localization of two 2026 California earthquakes with epicentral errors within 30 km. These results establish the viability of multimodal conversational foundation models for physical time-series reasoning and interactive operational seismology.

### Non-technical summary

Artificial intelligence (AI) has become very successful at automatically identifying earthquakes and their individual phase arrivals on continuous recordings. However, standard deep learning models act as "black boxes"—they output final numbers or classifications but cannot explain *why* they arrived at those results, making it difficult for human analysts to trust them in high-stakes monitoring networks. In this study, we bridge this gap by connecting continuous earthquake waveforms directly to a Large Language Model (similar to the technology powering modern conversational AI agents). We transform 3-component seismograms into a series of visual-temporal "tokens" that the conversational brain can "read" alongside regular text. Our model not only identifies earthquakes and seismic wave arrivals with high precision but can also write step-by-step, natural language explanations of its diagnostic process. This Chain-of-Thought reasoning reduced borderline classification errors by 52.2%. Ultimately, we show that human analysts can converse with raw earth monitoring data using simple, natural language queries, turning black-box AI tools into explainable, interactive virtual assistants for seismological research.

# Introduction

Deep Learning (DL) architectures have achieved remarkable success in seismology, particularly for tasks such as phase picking, event detection, source location, and magnitude estimation (Mousavi & Beroza, 2020a, 2022, 2023; Mousavi et al., 2020). This is largely due to the capabilities of neural network architectures like Convolutional Neural Networks (CNN), Long Short-Term Memory (LSTM) networks, and Transformers in extracting deep temporal features directly from large volumes of seismic time series (Zhu & Beroza, 2019; Mousavi et al., 2019b, 2020). Specifically, notable task-specific milestones span earthquake detection and waveform classification—including Generalized Phase Detection (GPD; Ross et al., 2018), CRED (Mousavi et al., 2019b), and EQTransformer (Mousavi et al., 2020); seismic phase picking—including PhaseNet (Zhu & Beroza, 2019), EQTransformer (Mousavi et al., 2020), multi-station neural operators (PhaseNO; Sun et al., 2023), and standardized cross-dataset benchmarks via SeisBench (Woollam et al., 2022); and earthquake magnitude estimation and source characterization—including ConvNetQuake_INGV (Lomax et al., 2019), MagNet (Mousavi & Beroza, 2020a), CREIME (Chakraborty et al., 2022), deep graph neural networks (van den Ende & Ampuero, 2020), and Transformer-based multi-station early warning and characterization (TEAM-LM; Münchmeyer et al., 2021), alongside broader community surveys (Mousavi & Beroza, 2022, 2023). However, these traditional deep learning models are typically trained from scratch using large labeled datasets and are structurally constrained to highly specialized, single-purpose tasks. Unlike foundation Large Language Models (LLMs) that exhibit robust zero-shot generalization to unseen domains and tasks, conventional seismological DL models lack the capacity to adapt to out-of-distribution seismic data without extensive and computationally expensive retraining. Furthermore, traditional models overwhelmingly operate as "black boxes"; they output rigid numerical predictions or classifications but provide no underlying physical rationale or explanation for those outputs. This stands in contrast to LLM-driven architectures, which can leverage CoT reasoning (Wei et al., 2022) to provide step-by-step natural language explanations alongside precise physical parameters, bridging the gap between raw physical waveforms and human-readable reasoning. The persistent lack of such interpretability and interactive capabilities in conventional deep learning models continues to pose a major barrier to trust and deployment in operational monitoring environments, where analysts must rapidly and reliably interact with the data and verify automated results.

To overcome the fragmentation of single-purpose networks, recent research has introduced seismic foundation models designed to learn generalizable waveform representations across multiple monitoring tasks. One major paradigm pre-trains domain-specific encoders directly on large seismic archives, including multimodal contrastive pre-training (SeisCLIP; Si et al., 2024), multi-task seismogram Transformers (SeisT; Li et al., 2024), self-supervised waveform foundation models (SeisLM; Liu et al., 2024), cross-task single-station foundation models (SeismicXM; Cai et al., 2026), and exploration seismic foundation models (SFM; Sheng et al., 2025). A parallel paradigm leverages cross-modal transfer from pre-trained LLMs—such as SeisMoLLM (Wang et al., 2026) in seismology alongside general time-series reprogramming and tokenization frameworks including Time-LLM (Jin et al., 2024) and OpenTSLM (Langer et al., 2025)—often adapting open-weight backbones such as Llama 3 (Dubey et al., 2024) via parameter-efficient Low-Rank Adaptation (LoRA; Hu et al., 2022). Crucially, however, both domain-pretrained seismic foundation models (SeisCLIP, SeisT, SeisLM, SeismicXM) and existing LLM-adapted seismic architectures (SeisMoLLM) remain strictly numeric prediction systems equipped with task-specific heads; they do not preserve generative natural-language CoT reasoning or interactive conversational prompting directly over continuous seismic waveforms.

The rapid evolution of LLMs in recent years has revolutionized the landscape of artificial intelligence, moving beyond simple pattern matching to demonstrate an extraordinary capacity for complex reasoning, zero-shot generalization, and CoT analysis. Built upon the self-attention mechanism of transformer architectures (Vaswani et al., 2017), these foundation models excel at capturing long-range contextual dependencies and constructing highly adaptable semantic spaces. Recently, the focus of LLM research has increasingly shifted toward multimodal integration, exploring how the structural reasoning patterns acquired during extensive text pre-training can be generalized to understand non-textual inputs (Alayrac et al., 2022; Fu et al., 2024; Li et al., 2023). However, translating these reasoning capabilities from the discrete text domain to continuous, high-frequency temporal data—such as seismograms—presents a complex modality challenge. Unlike natural language, which is inherently discrete and structured, seismic time-series data represent continuous physical processes characterized by multi-component noise, varied source-receiver geometries, and complex, scale-dependent wave-propagation physics, making direct alignment with discrete linguistic tokens a formidable structural barrier.

This modality alignment challenge represents the core technical hurdle preventing the resolution of the interpretability and adaptability limitations inherent to conventional seismological deep learning. While the traditional "black box" networks discussed above excel at mapping waveforms to isolated numerical metrics, they are structurally isolated from natural language and are therefore incapable of cross-modal translation. They cannot articulate why a certain feature was identified or explain the physical rationale behind their outputs because their latent representations lack semantic grounding. Consequently, resolving this bottleneck requires more than simply refining existing CNN or LSTM topologies; it demands a unified representation framework where continuous geophysical signals and discrete linguistic concepts can coexist. Without overcoming this structural barrier, seismological models will remain limited to single-purpose utilities, unable to leverage the broader contextual knowledge or reasoning frameworks that have transformed other scientific domains.

By bridging this modality gap, LLM-based architectures introduce a transformative paradigm shift that links high-level linguistic reasoning with raw seismic wavefield characteristics. In this study, we demonstrate that mapping patched 3-component physical waveforms directly into the latent space of a language model allows the system to treat continuous seismic signals as multimodal tokens. Consequently, the network can leverage its pre-trained reasoning faculties to bypass the traditional "black box" limitation. Rather than acting as an opaque, single-purpose classification or regression tool, this integrated approach enables the AI to output precise physical parameters alongside step-by-step, natural language rationales, effectively shifting seismological deep learning from rigid numeric prediction toward an interactive, interpretable, and conversational workflow.

# Data description

The STanford EArthquake Dataset (STEAD) (Mousavi et al., 2019) is a global dataset of labeled seismic signals, widely used for applying machine learning to seismology. It consists of approximately 1.2 million three-component waveforms, encompassing over 450,000 labeled earthquakes and various instances of seismic noise. Each 60-second waveform is paired with rich metadata such as arrival picks, source magnitude, and hypocentral location. For each task, we extract a subset of 200,000 three-component waveforms from the STEAD dataset. This total sample is partitioned into three distinct sets for model development and evaluation: a training split of 160,000 waveforms (80%) for parameter optimization, a validation split of 20,000 waveforms (10%) for hyperparameter tuning and early stopping, and a final testing split of 20,000 waveforms (10%) to assess generalization performance. This differs from the 60% training, 10% validation, and 30% testing splits of the full STEAD catalog implemented in SeisBench (Woollam et al., 2022), as we subsampled 200,000 stratified waveforms and allocated 80% to training to provide sufficient examples for cross-modal alignment within a computationally feasible training budget.

To maintain a high degree of fidelity and ensure a fair distribution across diverse earthquake categories, we use a data stratification strategy (Figure 1). This involves binning our global data subset based on the following specific metadata parameters:

- Magnitude characteristics, including type (local ML, body MB, or duration MD) and tiered intensity levels categorized as micro (<1), small (1 to 4.5), and moderate to large (>4.5).
- Hypocentral distance, partitioned into local (0 to 50 km), near-regional (50 to 150 km), regional (150 to 300 km), and regional to teleseismic (>300 km) intervals.
- Signal-to-Noise Ratio (SNR) profiles, with bins established for low quality (<10 dB), moderate clarity (10 to 40 dB), and high fidelity (>40 dB) recordings.

These specific SNR and distance thresholds were selected to mirror standard operational seismology categories, ensuring the model's performance is robust across both clean, near-source recordings and degraded, distant signals. This binning process prevents the model from overfitting to the most frequent small-scale local events, thereby enhancing its ability to recognize and reason over rare, high-magnitude seismic signatures. Additionally, we adopt a “greedy” stratification strategy, collecting the rarest bins first to maximize the diversity in our samples. To ensure numerical stability and consistent feature scaling across the dataset, all input waveforms undergo a min-max normalization process, scaling their amplitude values to a fixed range between -1 and 1 prior to model ingestion. In addition to the normalized time-series data, the model architecture is designed to ingest the statistical properties of the raw signals. Specifically, the mean and standard deviation for each component (East, North, and Vertical) are provided as auxiliary input features to preserve the original signal scale and offset information.

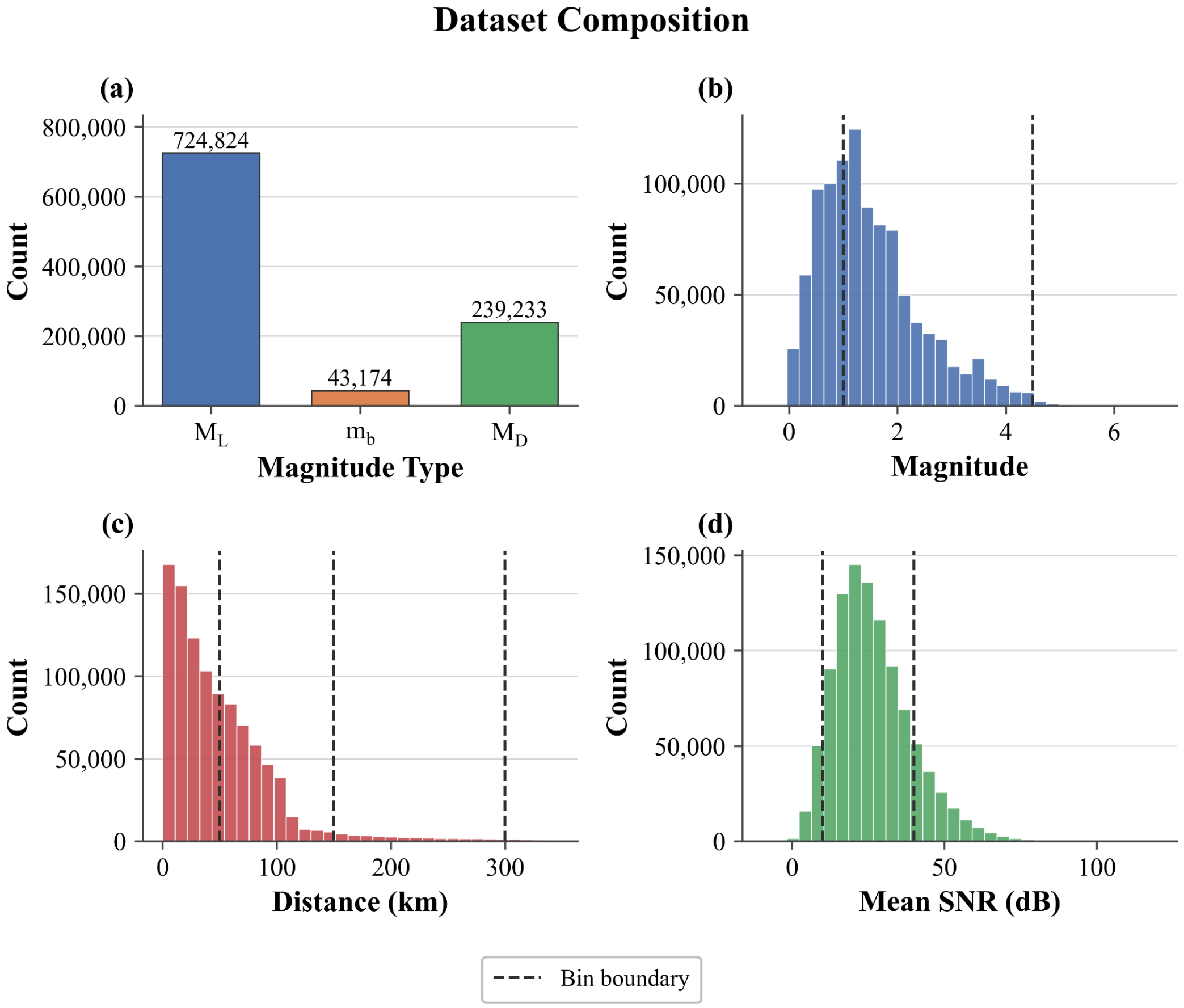

Figure 1. Distribution of variables used for the data stratification strategy. This figure illustrates the binning process applied to the seismic dataset for each task, categorized by magnitude characteristics, hypocentral distance, and Signal-to-Noise Ratio (SNR) profiles to ensure a balanced representation across earthquake categories. Counts reflect the full STEAD.

# Methods

We employ the OpenTSLM-Soft Prompting architecture (Langer et al., 2025), a framework that enables native integration of continuous, multivariate time-series data—such as the three-component seismic waveforms—into pre-trained large language models (LLMs). To bridge the modality gap between continuous physical signals and discrete text, the model first processes the raw seismic inputs (3 components). To ensure numerical stability, waveforms undergo min-max normalization (based on single station waveforms) to scale amplitude values between -1 and 1 (Figure 2). The normalized, multi-channel physical waveform $x \in \mathbb{R}^{C \times T}$ (where C = 3 channels, and T is the sequence length) is then divided into N non-overlapping patches of size $p$. A 1D convolutional layer projects each patch into an encoder embedding space of dimension $d_{enc}$. The tokenized representation for the $i$-th patch, $e_i \in \mathbb{R}^{denc}$, is computed as:

$$e_i = Conv1D(x_i) + P_i \tag{1}$$

where $x_i \in \mathbb{R}^{C \times p}$ represents the *i*-th patch, *Conv1D* is the projection layer, and $P_i \in \mathbb{R}^{denc}$, denotes a learnable positional encoding vector assigned to the *i*-th temporal index.

The patch sequence $E = [e_1, e_2, ..., e_N]$ is subsequently processed by a time-series encoder, a Transformer Encoder trained from scratch, yielding contextualized patch representations $H = [H1, H2, ..., HN] = TransformerEncoder(E)$, where $Hi \in \mathbb{R}^{denc}$ denotes the encoded hidden representation of the i-th patch. Because the LLM processes data in a specific dimensional space, a Multi-Layer Perceptron (MLP) projection layer maps the encoded time-series features into the $d_{llm}$-dimensional hidden space of the LLM backbone:

$$Z_i = MLP(H_i), \; where \; Z_i \in \mathbb{R}^{N \times d_{llm}} \; and \; z = [z1, ..., ZN] \in \mathbb{R}^{N \times d_{llm}} \qquad (2)$$

In this study, we use the open-weight LLaMa 3.2 1B (Dubey et al., 2024) as the LLM backbone. This specific model was selected because its 1-billion parameter scale strikes an optimal balance: it possesses robust natural language reasoning capabilities while remaining parameter-efficient enough for rapid, computationally feasible fine-tuning. This projection yields the time-series tokens $Z$.

We used a supervised seismic event-noise classification task to jointly pre-train ("warm up") both the Transformer Encoder and the MLP projection layer end-to-end through the frozen LLaMa 3.2 1B backbone. Rather than requiring a separate unsupervised calibration step, cross-modal alignment between the encoder outputs and the LLM's token embedding space emerges directly from backpropagating the task loss through the frozen LLM layers into the MLP projector (with learning rates of 2e-4 for the encoder and 1e-4 for the projector), forcing the projector to map seismic patch features into continuous soft-prompt tokens Zi that the LLM's self-attention layers can interpret alongside discrete text embeddings. While the original OpenTSLM architecture relies on classification heads for tasks like multichoice question answering, we use a dedicated regression head to achieve high floating-point accuracy for source distance and magnitude estimation tasks. By repurposing the same MLP architecture used to map time-series inputs into the LLM’s hidden space as the output regression head, the model efficiently saves parameter space while maintaining strong predictive performance.

Once projected, the time-series tokens are seamlessly integrated with text tokens via a soft prompting mechanism (Lester et al., 2021). Because the initial min-max normalization strips the waveform of its true scale, critical context is preserved by interleaving the time-series tokens with textual descriptions containing the original mean and standard deviation for each waveform component. The model treats this combined multimodal input as a single sequence. For example, a textual description token ($T_{desc}$) interleaved with the data takes the explicit form: [E component sampled at 100 Hz with mean=0.0012 and std=0.045], ensuring the LLM explicitly "reads" the scaling factors before processing the normalized patch vectors:

$$S = T_{pre} + [Z_1, T_{desc1}, Z_2, T_{desc2}, ..., Z_K, T_{descK}] + T_{post} \qquad (3)$$

where $T_{pre}$ and $T_{post}$ are the token embeddings for the introductory and concluding task prompts—typically contextual information (such as the expert seismologist persona and task instructions) and output formatting requirements (such as step-by-step reasoning and answer structure), respectively—and each ($Z_i$, $T_{desci}$) pair constitutes a chunk of time-series data and its corresponding statistical metadata (e.g., mean and standard deviation).

The unified sequence is finally passed to the pre-trained LLM, which is fine-tuned using parameter-efficient LoRA adapters (Hu et al., 2022). During this multi-task fine-tuning stage, the core parameters of the pre-trained LLaMa 3.2 1B backbone were kept frozen to preserve its pre-existing natural language reasoning capabilities. Parameter-efficient fine-tuning was achieved by injecting low-rank adapter (LoRA) matrices into the self-attention projection layers ($W_q$, $W_v$) of the LLM. The LoRA configuration utilized a rank $r = 16$, an alpha scaling factor $\alpha = 32$, and a dropout rate of 0.05, targeting only 1.2% of the total language model parameters for active gradient updates. This approach kept the computational footprint small while preventing catastrophic forgetting of natural language priors.

While this soft prompting approach is highly effective and parameter-efficient for capturing local temporal dependencies, it comes with specific architectural constraints. Because the time-series embeddings are concatenated directly with the text tokens, the memory cost scales quadratically with the sequence length due to the quadratic cost of self-attention. In practice, this restricts the maximum feasible waveform length (e.g., an imposed limit of 4096 timesteps or approximately 40 s for the 100Hz waveforms used in this study), highlighting a trade-off between sequence length capacity and computational efficiency in the SoftPrompt mechanism.

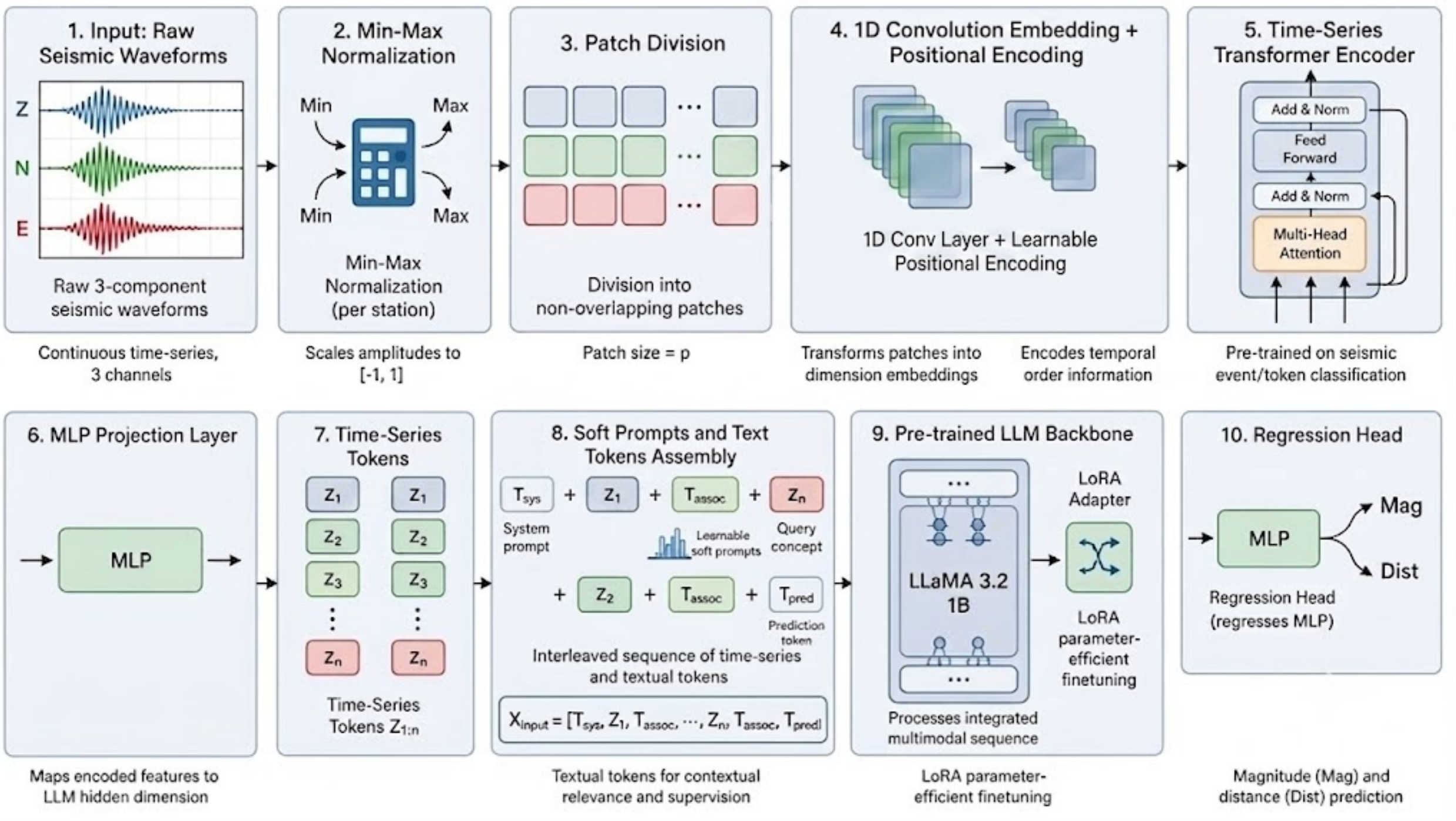

Figure 2. OpenTSLM-SoftPrompting workflow for seismic analysis, organized into three functional stages: (I) Seismic Waveform Patching & Encoding (Steps 1–5), where raw three-component (E, N, Z) waveforms undergo per-station min-max normalization, non-overlapping patch division, 1D convolutional embedding, and Transformer encoding; (II) Cross-Modal Projection & Prompt Assembly (Steps 6–8), where an MLP projector maps encoded waveform patches into the LLM's hidden dimension (Zi) and interleaves them with text

tokens containing raw component mean and standard deviation statistics (Tdesc) alongside introductory and concluding task prompts (Tpre, Tpost); and (III) LLM Self-Attention Reasoning & Task Prediction (Steps 9–10), where the LoRA-adapted LLaMa 3.2 1B backbone processes the unified sequence to generate autoregressive CoT rationales and classifications or predict continuous source parameters (magnitude and distance) via the weight-tied MLP regression head.

We used a waveform classification task for the encoder warming process with a learning rate of 2e-4 for the encoder and base, 1e-4 for the projector, and a total of 60 training epochs. Subsequent tasks transitioned to low-rank adaptation (LoRA) for fine-tuning, employing a learning rate of 2e-4 for the encoder and 1e-4 for both the projector and LoRA over 20 training epochs. Throughout all stages, an early-stopping criterion was enforced to halt training if validation loss failed to improve for 5 consecutive epochs, ensuring the return of the best-performing model weights. All training phases were executed using NVIDIA H100 80GB GPUs, requiring about 43 hours for the initial 60-epoch encoder warm-up phase, and 18 hours for each subsequent 20-epoch multi-task LoRA fine-tuning stage.

# Results

To evaluate the capability of this approach for learning seismic features, we utilized a sequence of quantitative and reasoning tasks, where each stage (except phase picking) built upon the representations learned from previous checkpoints. The model was evaluated on its ability to classify waveforms, explicitly reason about its predictions, identify temporal phase arrivals, and estimate physical earthquake source parameters.

The original OpenTSLM implementation uses multiple-choice tasks, which provide a constrained set of answers for the model to select from, as a warm-up for the encoder. Similarly, we choose a waveform classification task (e.g., is an earthquake, is noise) with finite answer choices as an equivalent problem. This allows the model to learn differentiating features in waveforms that will help produce better embeddings, which will benefit the subsequent regression-based tasks.

For the regression tasks, we add a regression head to improve the floating-point accuracy of our predictions. This uses the same MLP projector that maps time-series inputs to the LLM’s hidden space. Tying the input embedding to the output embedding, in this case, using the same projector, saves parameter space while also maintaining similar performance (Press & Wolf, 2017).

## Waveform Classification and Chain-of-Thought Reasoning

The model demonstrated exceptional performance on the foundational task of distinguishing between earthquake signals and seismic noise, achieving 99.8% accuracy, 99.8% precision, and 99.7% recall (Figure 3).

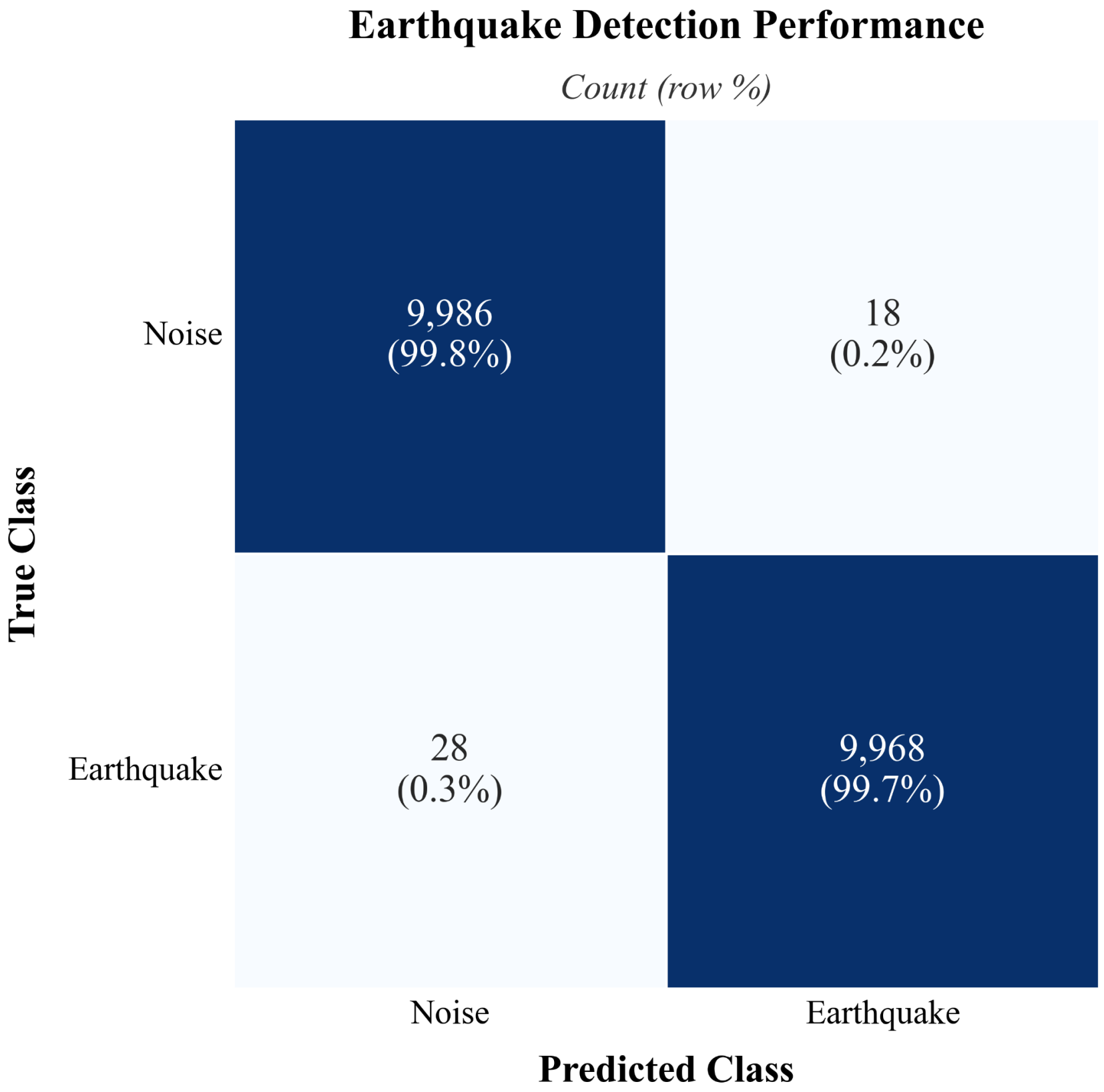

Figure 3. Confusion matrix for the Waveform Classification testing dataset (20,000 sample waveforms). This visualization shows the model's performance in distinguishing between earthquake signals and seismic noise, reflecting an accuracy of 99.8%.

An advantage of this framework is the Natural Language Processing (NLP) capabilities of the utilized LLM weight. In addition to the prompting, the model has CoT reasoning (Wei et. al., 2022) capability. We used this capability of the model to investigate the small fraction of misclassified waveforms. By prompting the model to generate rationales before making a classification, the classification error was further reduced by 52.2%, leaving only 22 misclassified events in our test set (99.9% precision, accuracy, and recall). Besides its constraining effects, the chain-of-thought reasoning can help to perform diagnostic investigations. For instance, it can help us to find which features caused the model to misclassify events. An analysis of the generated rationales for the misclassified events revealed that the model's remaining errors clustered into three distinct failure modes:

1. Visual Hallucination & Feature Blindness: The model occasionally described signals as "uniform" or "stable" despite the presence of visually obvious phase arrivals and large amplitude deviations.
2. Transient Noise Misclassification: Artificial glitches or symmetrical noise bursts were incorrectly mapped to physical tectonic ruptures, such as being mislabeled as "primary waves".

3. Coda Hallucination in Continuous Noise: The model hallucinated typical earthquake envelopes (sudden onset followed by gradual decay) when evaluating continuous harmonic waves or permanent step-changes in background noise.

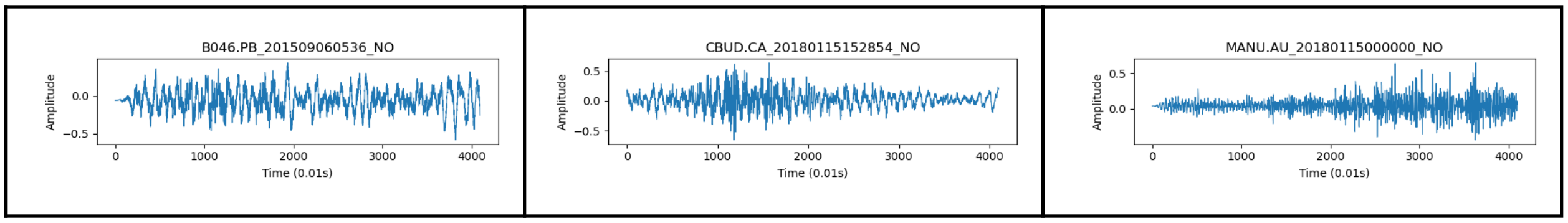

Figure 4. 'Problematic' examples that remain misclassified after chain-of-thought reasoning task from (a) Visual Hallucination & Feature Blindness cluster, (b) Transient Noise Misclassification cluster, and (c) Coda Hallucination in Continuous Noise cluster.

These distinct failure modes suggest that the 1D convolution patching process may occasionally obscure high-frequency phase onsets, causing the model to over-rely on broad amplitude envelopes rather than sharp transient arrivals when making borderline classification decisions.

## Temporal Predictions: Phase Picking and Origin Time

The model successfully identified seismic phase arrival times with high precision, though performance varied between P-waves and S-waves. For P-wave arrivals, the model achieved a Mean Absolute Error (MAE) of 0.067 seconds and a Root Mean Squared Error (RMSE) of 0.339 seconds, displaying a strong linear relationship with the ground truth alongside minor overfitting around the 4-to-10 second marks. S-wave predictions yielded a slightly higher MAE of 0.244 seconds and an RMSE of 1.686 seconds (Figure 5a and b). For Origin Time prediction, which uniquely provided the model with the temporal context of P- and S-wave arrivals, the model achieved an MAE of 0.962 seconds and an RMSE of 1.701 seconds. The predictions maintained a clear linear relationship with the true absolute time of the earthquake's origin (Figure 5c and d).

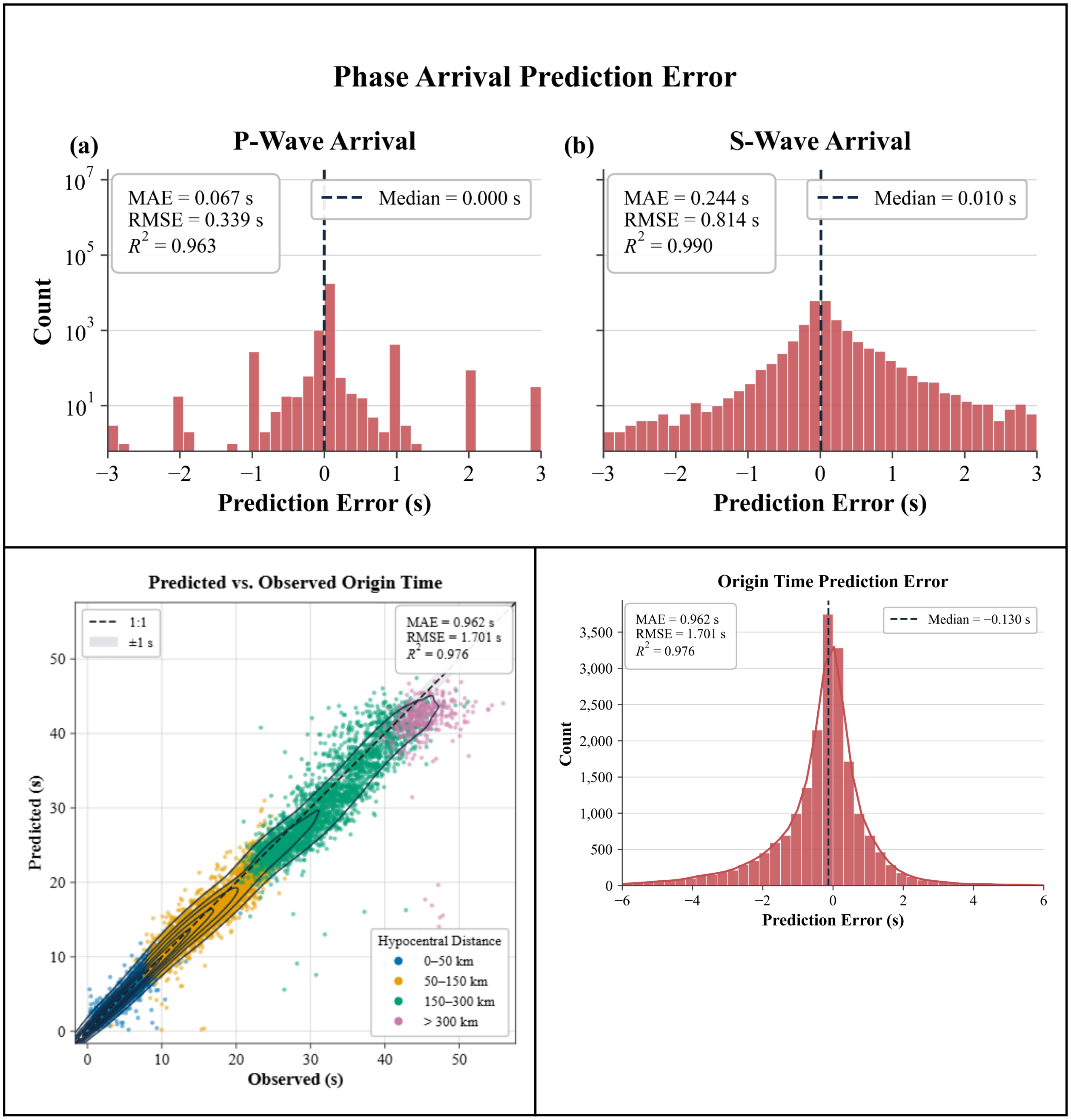

Figure 5. Error histograms for seismic phase arrival time and origin time (with respect to the P arrival) estimations. This figure displays the distribution of prediction errors for (a) P-wave arrivals, (b) S-wave arrivals, (c) prediction versus ground truth values for the origin time, color-coded by hypocentral distance bin, and (d) associated error distribution histogram.

## Earthquake Source Parameter Estimation

We evaluated the model's regression head on predicting continuous physical parameters, observing varying degrees of success constrained by the single-station nature of our dataset. The model predicted earthquake magnitude with an MAE of 0.436 units and an RMSE of 0.576 units (Figure 6a and b; cf. Mousavi & Beroza, 2020a). While a strong linear relationship was observed for the majority of the data, the model's accuracy tailed off for larger magnitudes (greater than 4.5), likely due to the scarcity of high-magnitude examples in the training distribution. Additionally, the model performed best on duration magnitude estimates (Md), which rely on the length of the input waveform rather than peak amplitudes to determine the intensity of the earthquake. This task is better-suited for language models since it does not rely on the interpretation of floating-point numbers. The main source of errors in the magnitude task came from Ml magnitudes at local distances and waveforms with a low signal-to-noise ratio (Figures 6a, b, and c). The test-set accuracy across three evaluation magnitude intervals (<1.5, 1.5–4.5, and >4.5) is summarized in Table 1. Distance estimation yielded an MAE of 15.7 km and an RMSE of 27.5 km. Although a clear linear relationship exists, the predictions exhibit considerable scatter, which is an expected limitation when predicting epicentral distance from single-station seismograms without a multi-station network context (Figures 6e and f; Mousavi & Beroza, 2020b). Future iterations of this architecture could resolve this scatter by accepting multi-station waveform arrays simultaneously, allowing the LLM's self-attention mechanism to natively triangulate differential arrival times across the network.

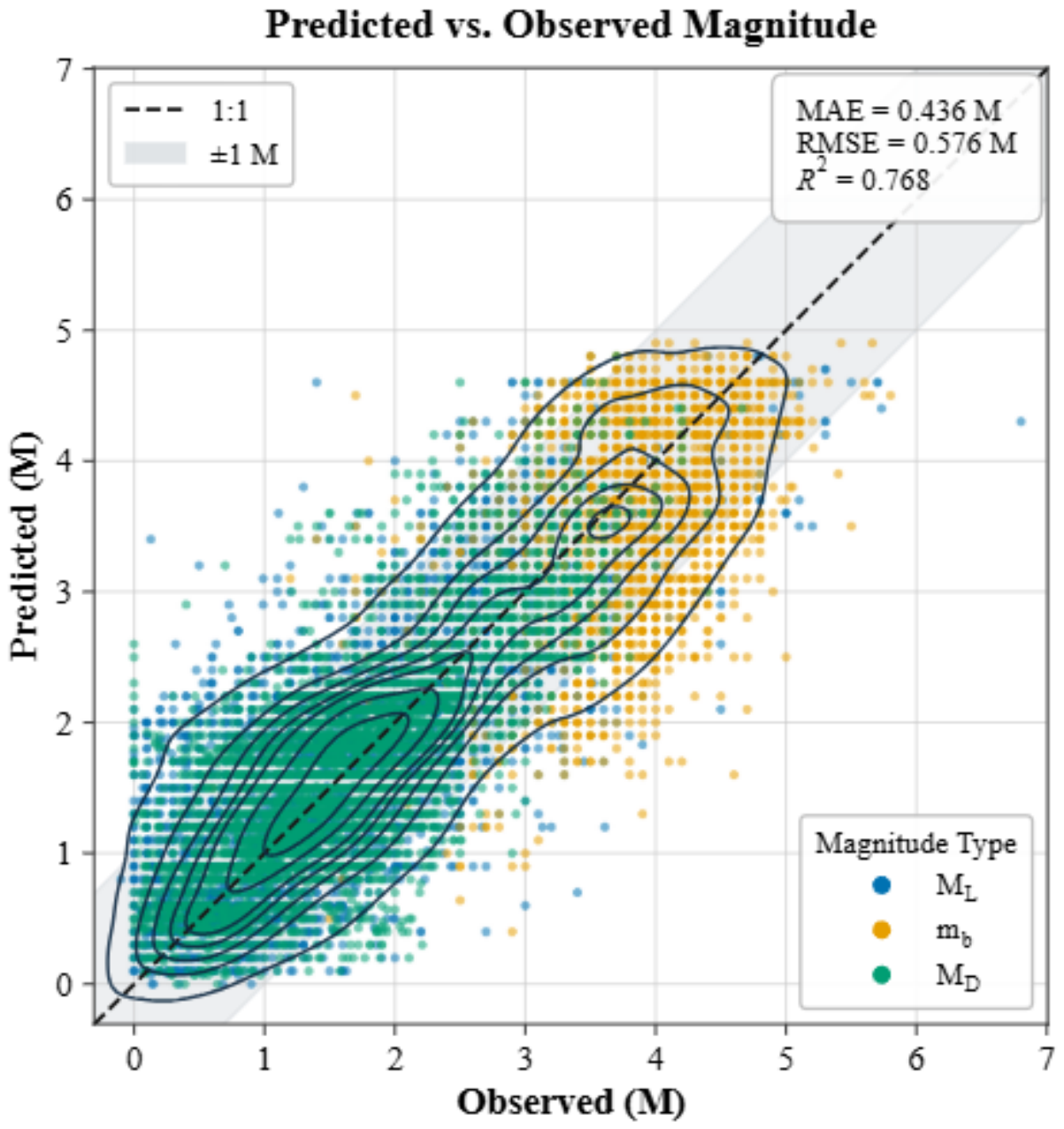

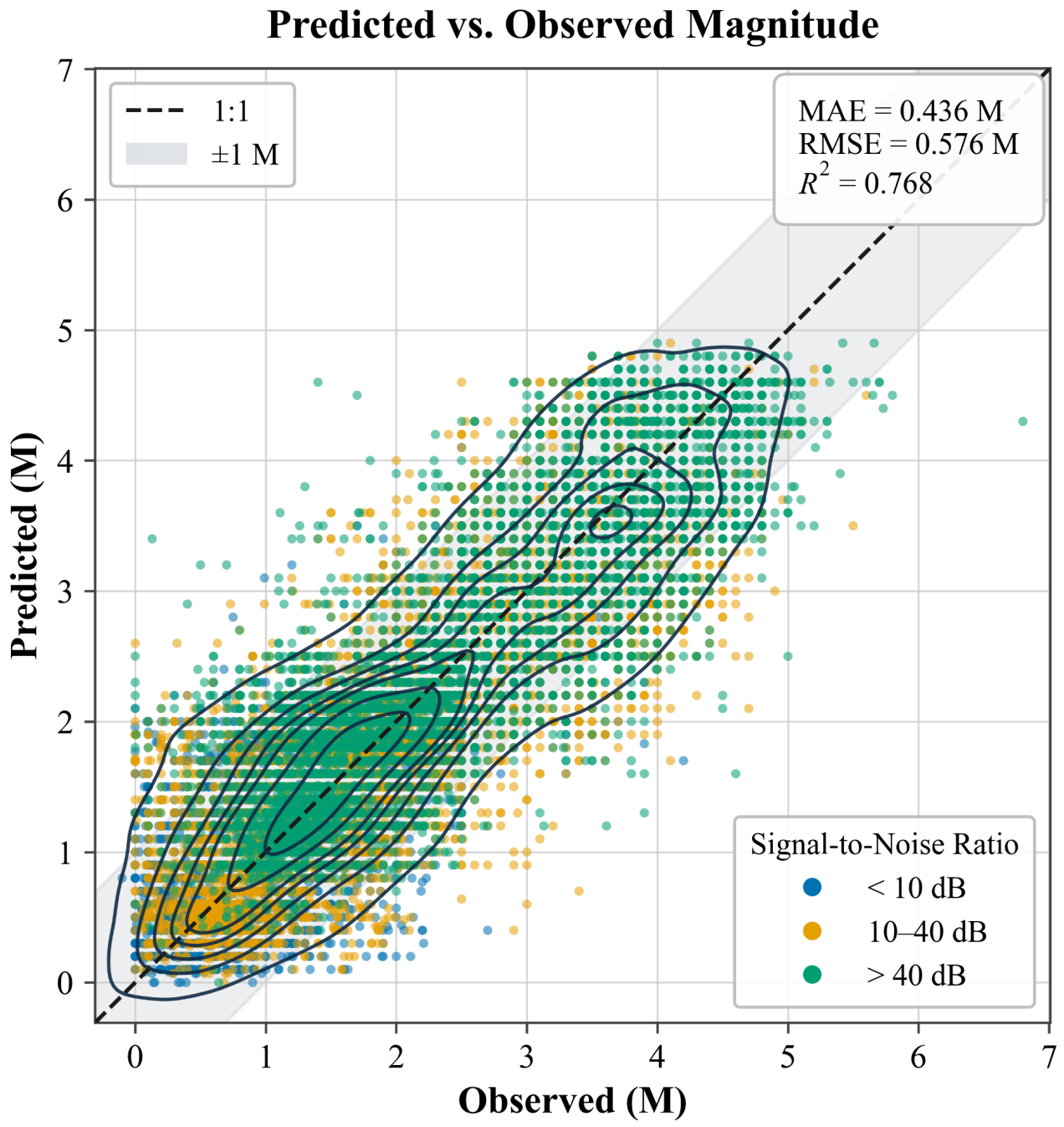

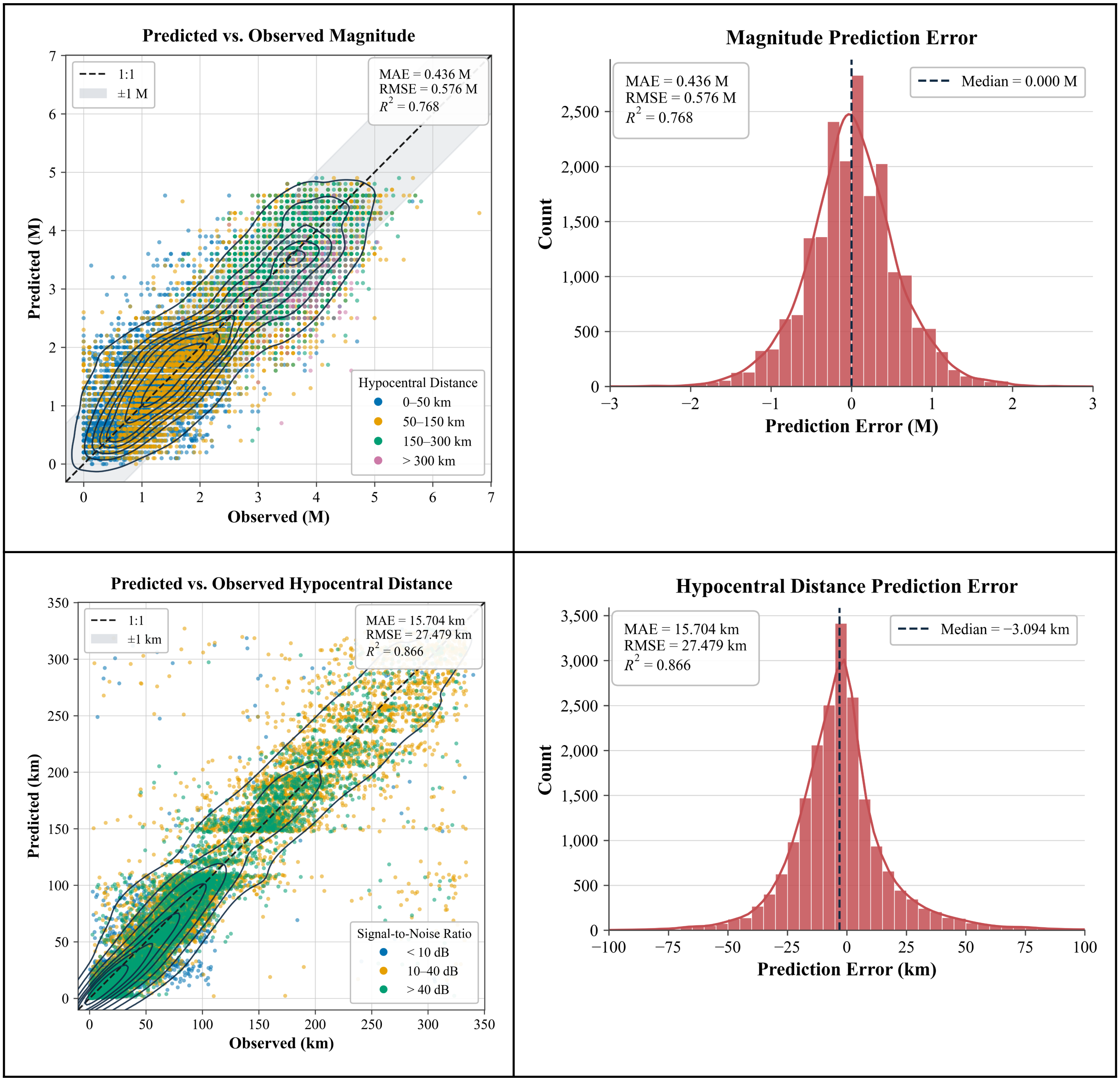

Figure 6. Performance metrics for Earthquake Magnitude estimation (top) and Epicentral Distance estimation (bottom). Prediction versus ground truth values for earthquake magnitude, color-coded by a) signal-to-noise ratio bin, b) magnitude type bin, and c) hypocentral distance bin. d) Error distribution histogram for the magnitude prediction task. e) scatter plot presenting the epicentral distance estimation vs ground truth, color-coded by signal-to-noise ratio bin, and f) associated histogram.

**Table 1. MAE per magnitude bin, alongside the number of examples included in the testing set.**

| Magnitude | MAE | Count |
|---|---|---|
| **<1.5** | 0.415 | 7390 |
| **1.5–4.5** | 0.437 | 12187 |
| **>4.5** | 0.673 | 348 |

## Ablation Study

We perform an ablation study to measure the contribution of training examples to model accuracy, specifically for the phase picking task. We train 4 models with varying training dataset sizes, ranging from 160,000 to 24,000 examples. We create an additional ablation testing dataset excluding examples in the training, testing, and validation sets from any of the models, to ensure no data leakage. Each dataset is created using the same stratification strategy outlined in the data section. The impact of training data size on phase picking performance is significant (Table 2). The steep degradation in P-wave Mean Absolute Error—dropping from 0.067s to 0.388s when reducing the dataset to 24,000 samples—suggests that the model heavily depends on data volume to learn the subtle, high-frequency characteristics of initial P-wave onsets. Conversely, S-waves, which typically possess larger amplitudes and lower frequencies, show less relative degradation, indicating their macroscopic features are more easily generalized from smaller datasets.

**Table 2. The results of ablation tests for phase picking tasks.**

| Training Size | P-Wave MAE (s) | P-Wave $R^2$ | S-Wave MAE (s) | S-Wave $R^2$ |
|---|---|---|---|---|
| **160k** | 0.067 | 0.963 | 0.244 | 0.990 |
| **80k** | 0.124 | 0.922 | 0.422 | 0.967 |
| **40k** | 0.276 | 0.475 | 0.827 | 0.910 |
| **24k** | 0.388 | 0.838 | 0.878 | 0.939 |

To contextualize our model's quantitative performance across all evaluated tasks, Table 3 compares OpenTSLM-Seismic against both representative task-specific deep learning baselines—CRED (Mousavi et al., 2019b), EQTransformer (Mousavi et al., 2020), PhaseNet (Zhu & Beroza, 2019; evaluated via SeisBench in Münchmeyer et al., 2022), MagNet (Mousavi & Beroza, 2020a), and Bayesian single-station location (Mousavi & Beroza, 2020b)—and recent seismic foundation models evaluated on STEAD, including SeisT (Li et al., 2024), SeisLM (Liu et al., 2024), SeisCLIP (Si et al., 2024), and SeisMoLLM (Wang et al., 2026). Because prior studies differ in STEAD partitioning (e.g., our 200,000-trace stratified 80/10/10 subset versus full-catalog SeisBench splits or 10% few-shot benchmarks in Wang et al., 2026) and metric definitions, Table 3 reports each study's native evaluation protocol alongside its metrics to ensure transparent comparison, while Table 4 contrasts architectural capabilities across seismic foundation models.

On earthquake detection, OpenTSLM-Seismic achieves 99.8% accuracy (99.9% with CoT prompting), matching state-of-the-art dedicated detectors (CRED, EQTransformer) and foundation models (SeisLM, SeisT). On continuous arrival-time picking, magnitude estimation, and single-station epicentral distance estimation, dedicated point-wise networks operating at full 100 Hz sample resolution (PhaseNet, EQTransformer, MagNet, Mousavi & Beroza, 2020b) as well as multi-task foundation models equipped with specialized waveform encoders and numeric heads (SeisT-L, SeisMoLLM) achieve lower numerical residuals than our patch-tokenized backbone. This performance difference directly reflects the architectural trade-off of compressing raw waveforms into non-overlapping patches and min-max normalizing amplitudes prior to projection into a general-purpose 1B-parameter language model (Llama 3.2 1B; Dubey et al., 2024). Critically, however, Table 4 highlights that OpenTSLM-Seismic is the only framework among these models that preserves generative natural-language CoT reasoning and interactive conversational prompting directly over raw continuous three-component waveforms.

**Table 3. Quantitative comparison of OpenTSLM-Seismic against representative task-specific deep learning baselines and seismic foundation models evaluated on the STEAD dataset. Because studies employ different STEAD subsets and reporting conventions, evaluation settings are noted in each entry.**

| Task | Metric | Task-Specific DL Baselines (STEAD) | Seismic Foundation Models (STEAD) | OpenTSLM-Seismic (Ours; 200k Stratified Split) | Key Trade-Off & Interpretive Note |
| --- | --- | --- | --- | --- | --- |
| **Event Detection** | Accuracy / $F_1$ / AUC | **99.5%–100%** $F_1$ / Acc (CRED, Mousavi et al., 2019b; EQTransformer, Mousavi et al., 2020) | High ROC AUC across 5%–100% splits (SeisLM, Liu et al., 2024); competitive AUC / classification transfer (SeisCLIP, Si et al., 2024) | **99.8%** Acc (Base) / **99.9%** Acc, Precision, Recall (with CoT) | Matches specialized SOTA while generating step-by-step natural-language CoT rationales (52.2% error reduction) |
| **P-Wave Picking** | MAE (s) / $F_1$ | **0.01–0.03 s** MAE (EQTransformer, Mousavi et al., 2020; PhaseNet via SeisBench, Münchmeyer et al., 2022); $F_1$ = 97.1%–97.4% (Wang et al., 2026) | $F_1$ = **97.53%** (SeisT-L) / **97.47%** (SeisMoLLM, 10% split; Wang et al., 2026); low RMSE curves across 5%–100% splits (SeisLM, Liu et al., 2024) | **0.067 s** MAE, 0.339 s RMSE ($R^2$ = 0.963) | Sub-decisecond precision despite coarse patch-level tokenization into an LLM backbone |
| **S-Wave Picking** | MAE (s) / RMSE | **0.04–0.08 s** MAE (EQTransformer, Mousavi et al., 2020; PhaseNet via SeisBench, Münchmeyer et al., 2022) | Outperforms PhaseNet & EQTransformer baselines on S-phase picking (SeisT, Li et al., 2024; SeisMoLLM, Wang et al., 2026; SeisLM, Liu et al., 2024) | **0.244 s** MAE, 1.686 s RMSE ($R^2$ = 0.990) | Emergent S-wave onsets are partially smoothed by non-overlapping 1D convolutional patching |
| **Magnitude Estimation** | MAE / $\sigma$ (units) | **$\sigma \approx$ 0.20** (near-zero mean error; MagNet, Mousavi & Beroza, 2020a); MAE = **0.259** ($R^2$ = 0.868; MagNet on 10% split in Wang et al., 2026) | MAE = **0.229** ($R^2$ = 0.897, SeisT-L) / **0.228** ($R^2$ = 0.865, SeisMoLLM, 10% split; Wang et al., 2026) | **0.436** MAE, 0.576 RMSE ($R^2$ = 0.768) | Min-max normalized patches + text scale tokens vs. raw-amplitude waveform encoders |
| **Single-Station Distance** | MAE / $\sigma$ (km) | Mean error **0.23 km**, **$\sigma$ = 5.42 km** for epicentral distance; **7.3 km** mean full-epicenter error (Mousavi & Beroza, 2020b) | MAE = **3.72 km** ($R^2$ = 0.975, SeisT-L) / **3.46 km** ($R^2$ = 0.978, SeisMoLLM, 10% split; Wang et al., 2026); improved residual concentration (SeisCLIP, Si et al., 2024) | **15.7 km** MAE, 27.5 km RMSE ($R^2$ = 0.866) | Unified soft-prompted LLM regressor vs. dedicated multi-scale waveform encoders / BNNs |

To further clarify how OpenTSLM-Seismic differs conceptually and functionally from emerging seismic foundation models, Table 4 compares backbone design, pre-training strategy, input representation, supported downstream tasks, natural-language Chain-of-Thought (CoT) reasoning, and interactive conversational prompting across SeisCLIP (Si et al., 2024), SeisT (Li et al., 2024), SeisLM (Liu et al., 2024), SFM (Sheng et al., 2025), SeisMoLLM (Wang et al., 2026), SeismicXM (Cai et al., 2026), U-Trans (Saad et al., 2026), and OpenTSLM-Seismic. While existing seismic foundation models—including LLM-adapted numeric architectures such as SeisMoLLM—replace language generation with task-specific numeric heads, OpenTSLM-Seismic uniquely preserves autoregressive natural-language CoT rationales and prompt-driven interactivity directly over continuous three-component waveforms.

**Table 4. Architectural and capability comparison of OpenTSLM-Seismic with recent seismic foundation models.**

| Model | Backbone & Pre-Training | Input Representation | Supported Tasks | Natural-Language CoT | Interactive Prompting |
| --- | --- | --- | --- | --- | --- |
| **SeisCLIP (Si et al., 2024)** | Transformer + MLP; multimodal contrastive pre-training on STEAD | Time-frequency spectrograms + event metadata | Event classification, localization, distance, focal mechanism | No | No |
| **SeisT (Li et al., 2024)** | Multi-scale Seismogram Transformer; supervised multi-task | Raw 3-component waveforms | Detection, P/S picking, polarity, magnitude, back-azimuth, distance | No | No |
| **SeisLM (Liu et al., 2024)** | CNN + wav2vec2 / BERT Transformer; self-supervised contrastive | Raw 3-component waveforms | Detection, phase ID, onset regression, foreshock / aftershock | No | No |
| **SFM (Sheng et al., 2025)** | Vision Transformer; self-supervised masked autoencoding (MAE) | 2D/3D exploration seismic sections | Subsurface interpretation, denoising, interpolation, fault/facies | No | No |
| **SeisMoLLM (Wang et al., 2026)** | Cross-modal transfer from pre-trained GPT-2 via LoRA + task heads | Multi-scale conv + latent patched 3-comp. waveforms | P/S picking, polarity, magnitude, back-azimuth, distance | No | No |
| **SeismicXM (Cai et al., 2026)** | Conv encoder + bidirectional Transformer + multi-task decoders | Raw single-station 3-component waveforms | Phase picking, P-wave polarity, event classification, reconstruction | No | No |
| **U-Trans (Saad et al., 2026)** | U-Net + Compact Conv. Transformer; time-frequency reconstruction | Raw 3-component waveforms | Phase picking, location, magnitude, P-wave polarity | No | No |
| **OpenTSLM-Seismic (Ours)** | Soft-prompted Llama 3.2 1B + 1D Conv + Transformer + LoRA (1.2%) + tied MLP head | Normalized 3-comp. patches + interleaved scale tokens ($T_{desc,i}$) | Detection, P/S picking, origin time, magnitude, distance, CoT diagnostics | **Yes** | **Yes** |

## Application for Event Location

We applied the trained model to the raw waveforms of two earthquakes between January 1, 2026, and April 1, 2026, in California (Figure 7). The model was asked to pick P- and S-wave arrivals, after which we inverted the source location using the Geiger Method (Geiger, 1912). The estimated epicentral locations are within 30km from the ground truth. This was obtained with a rough velocity model and a limited number of stations distributed unevenly around the earthquake location. While a 30 km localization error is large compared to the precision of modern dense arrays, achieving this accuracy using a rudimentary velocity model and unoptimized station geometry demonstrates the practical viability of LLM-derived phase picks for rapid, automated preliminary cataloging.

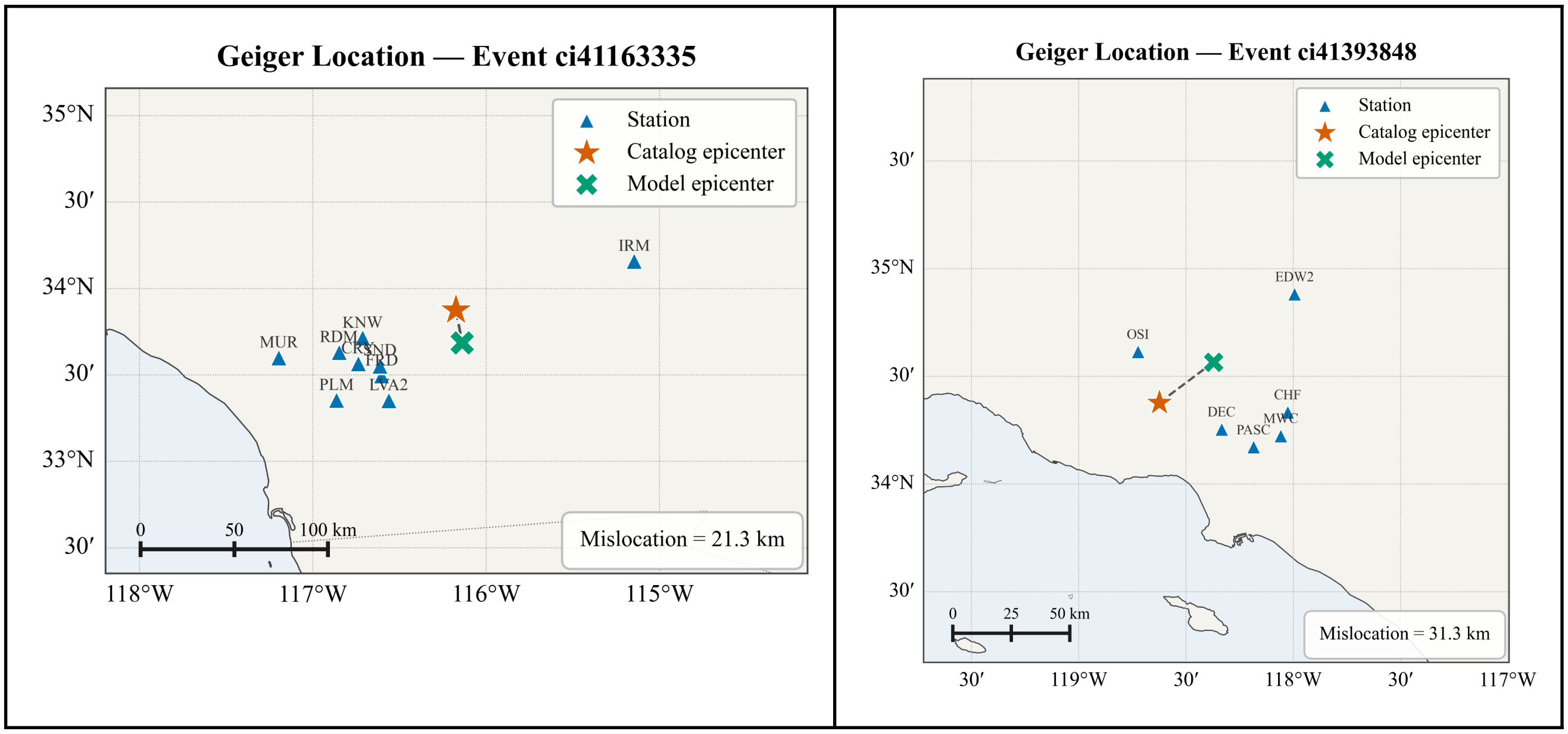

Figure 7. This figure displays the localization results (predicted vs. actual location) for (a) a M1.6 earthquake near Indio, CA (USGS event CI41163335), and (b) a M1.5 earthquake near Valencia, CA (USGS event CI41393848), derived based on phase arrivals picked by the fine-tuned model.

# Discussion

The findings of this study demonstrate that the high-level features learned by large language models during extensive pretraining on text are remarkably transferable to specialized seismological signal processing tasks. By employing a streamlined architecture consisting of a dedicated regression head and a fixed MLP projector to map seismic data into the LLM's latent space, we achieved high floating-point precision on tasks such as phase-picking and magnitude estimation. Across our evaluated tasks, different components of the architecture drive specific performance gains: for continuous arrival-time and source parameter estimation, the combination of the weight-tied MLP regression head (which avoids text-token discretization of floating-point numbers) and the interleaved statistical scaling tokens Tdesci (which preserve raw amplitude scale after min-max normalization) contributes most critically; for event classification, autoregressive CoT prompting of the pre-trained LLaMa 3.2 1B backbone provides the decisive improvement by reducing borderline classification errors by 52.2%; and for fine-scale P-wave onset picking, training data volume is the primary driver, reducing P-wave MAE by 82.7% as training samples scale from 24,000 to 160,000 (Table 2). Given a relatively modest training budget of 200,000 samples, the regression performance is highly encouraging, particularly the model's robust generalization capability. Notably, in a preliminary proof-of-concept test, the system was applied to two 2026 microearthquakes in California—events recorded outside the training temporal window.

It is also important to contextualize the role of dataset scale in our framework. Rather than training a seismic foundation model from scratch, our approach adapts a pre-trained text foundation model (LLaMa 3.2 1B) to seismic waveforms via parameter-efficient LoRA fine-tuning (updating only 1.2% of backbone weights). While our ablation study (Table 2) demonstrates that 160,000 stratified waveforms from the globally diverse STEAD catalog are sufficient to align the time-series encoder with the LLM's latent space for local and near-regional recordings, training on a single 200,000-sample subset does not guarantee universal zero-shot generalization across all tectonic settings, teleseismic distances, or non-standard instrumentation. Expanding training across multi-regional benchmark repositories such as SeisBench (Woollam et al., 2022; Münchmeyer et al., 2022) will be essential for establishing a truly universal geophysical foundation model.

A central practical question for multimodal LLM adoption in seismology is when a conversational language-model backbone offers genuine value over specialized deep learning models and non-generative seismic foundation models. As quantified in Table 3, dedicated point-wise architectures operating directly on full-resolution 100 Hz waveforms (e.g., PhaseNet, EQTransformer, MagNet, and Mousavi & Beroza, 2020b) and domain-focused foundation models (e.g., SeisT, SeisLM, and SeisMoLLM) achieve tighter arrival-time, magnitude, and single-station distance residuals than OpenTSLM-Seismic. For fully automated, ultra-low-latency operational pipelines where millisecond picking precision or minimal computational footprint is paramount, specialized convolutional/Transformer pickers and compact waveform foundation models remain the most efficient choice.

Conversely, OpenTSLM-Seismic demonstrates a distinct operational niche that neither task-specific networks nor non-generative seismic foundation models—including LLM-adapted numeric models such as SeisMoLLM (Wang et al., 2026)—currently address: interactive, human-interpretable waveform reasoning. By retaining generative language modeling through lightweight LoRA adapters (1.2% of backbone weights), our framework achieves three practical capabilities directly relevant to observatory workflows: (1) improved borderline reliability via explicit reasoning, cutting event-detection errors by 52.2% (reaching 99.9% accuracy) when prompted to articulate physical waveform characteristics before deciding; (2) transparent error diagnosis and dataset auditing, allowing analysts to inspect whether discrepancies arise from patching artifacts ("visual hallucination") or from ground-truth catalog mislabeling in benchmarks such as STEAD (Aguilar Suarez & Beroza, 2025); and (3) unified natural-language accessibility, enabling analysts and non-specialist researchers to query continuous three-component waveforms and metadata through a single conversational interface. Looking ahead, the most impactful operational design is likely a hybrid architecture: pairing high-resolution, domain-pretrained seismic encoders (such as SeisLM or SeisT) to eliminate the patch-smoothing bottleneck in phase picking and magnitude estimation, while projecting their embeddings into a conversational LLM backbone to provide analyst-ready CoT verification, quality control, and interactive exploration.

The localization of these two 2026 California earthquakes (the Indio M1.6 and Valencia M1.5 events) illustrates the potential of the model to process seismogram data under diverse recording conditions. Conventional deep learning architectures frequently suffer from performance degradation when deployed on data recorded years after their training window due to subtle shifts in instrument responses, cultural noise levels, or localized regional seismicity patterns. Because our architecture grounds normalized waveform shapes with explicit raw statistical scaling factors (the interleaved mean and standard deviation tokens), the LLM's self-attention mechanisms remain resilient to absolute amplitude variations and local instrument drifts. This performance demonstrates that aligning physical parameters with a pre-trained language prior creates a more robust foundation for continuous monitoring than purely numeric deep learning frameworks.

The CoT reasoning capability of the model provides a fast and effective approach for investigating the model’s underlying decision-making process and debugging. By prompting the model to generate rationales before making a classification, error rates were reduced by 52.2%. This interpretability allowed for the identification of specific failure modes, such as visual hallucinations where the model failed to recognize obvious phase arrivals, and transient noise misclassification. Importantly, when operating at a 99.9% classification accuracy regime (only 22 discrepancies out of 20,000 test waveforms), a substantial fraction of the apparent 'misclassifications' may reflect ground-truth catalog label errors rather than model failures. Recent systematic audits of seismological machine learning benchmarks have shown that STEAD contains mislabeled examples, including designated noise traces that contain uncataloged microearthquakes or impulsive transients (Aguilar Suarez & Beroza, 2025). Notably, in several of our inspected failure cases (Figure 4), the model flagged traces labeled as noise (_NO) and articulated CoT rationales describing impulsive P-wave-like onsets and coda decay—suggesting that multimodal CoT reasoning can also serve as an automated auditing tool to identify and clean label errors in large-scale seismological datasets.

The phenomenon of "visual hallucination" highlights a fundamental limitation of uniform time-series patching in multimodal LLMs. When physical waveforms are sliced into rigid, non-overlapping patches (e.g., $p = 50$ or 100 samples), high-frequency, impulsive features like initial P-wave onsets can become smeared within a single token. If the projection layer maps this average energy signature to a latent token that the LLM decodes as "quiescent background noise", the text generation interface will confidently describe the segment as "stable". This demonstrates that visual hallucination in physical LLMs is not merely a linguistic failure, but a representation bottleneck. Future iterations should explore multi-scale patching or adaptive wavelets to preserve high-frequency transients before LLM projection. Furthermore, the prompting capabilities of these open-source models provide an efficient way for seismic analysts to interact with waveform data through a conversational interface (Figure 8). Importantly, while Figure 8 displays a plotted mean waveform trace for visual reference, the model does not ingest an image; rather, it receives the unified sequence of projected 3-component numerical patch embeddings Zi interleaved with statistical scaling tokens Tdesci and wrapped by the text prompts Tpre and Tpost (Equation 3). During CoT inference, the LLM autoregressively generates a step-by-step natural language rationale describing the physical signal characteristics token-by-token before emitting its final classification token ("Answer: [1]" or "Answer: [0]"), conditioning the final prediction on its own intermediate physical reasoning.

Furthermore, the prompting capabilities of these open source models provide an efficient way for the interaction of the seismic analysts with data, lowering the barrier to entry for complex analysis through a conversational interface (Figure 8).

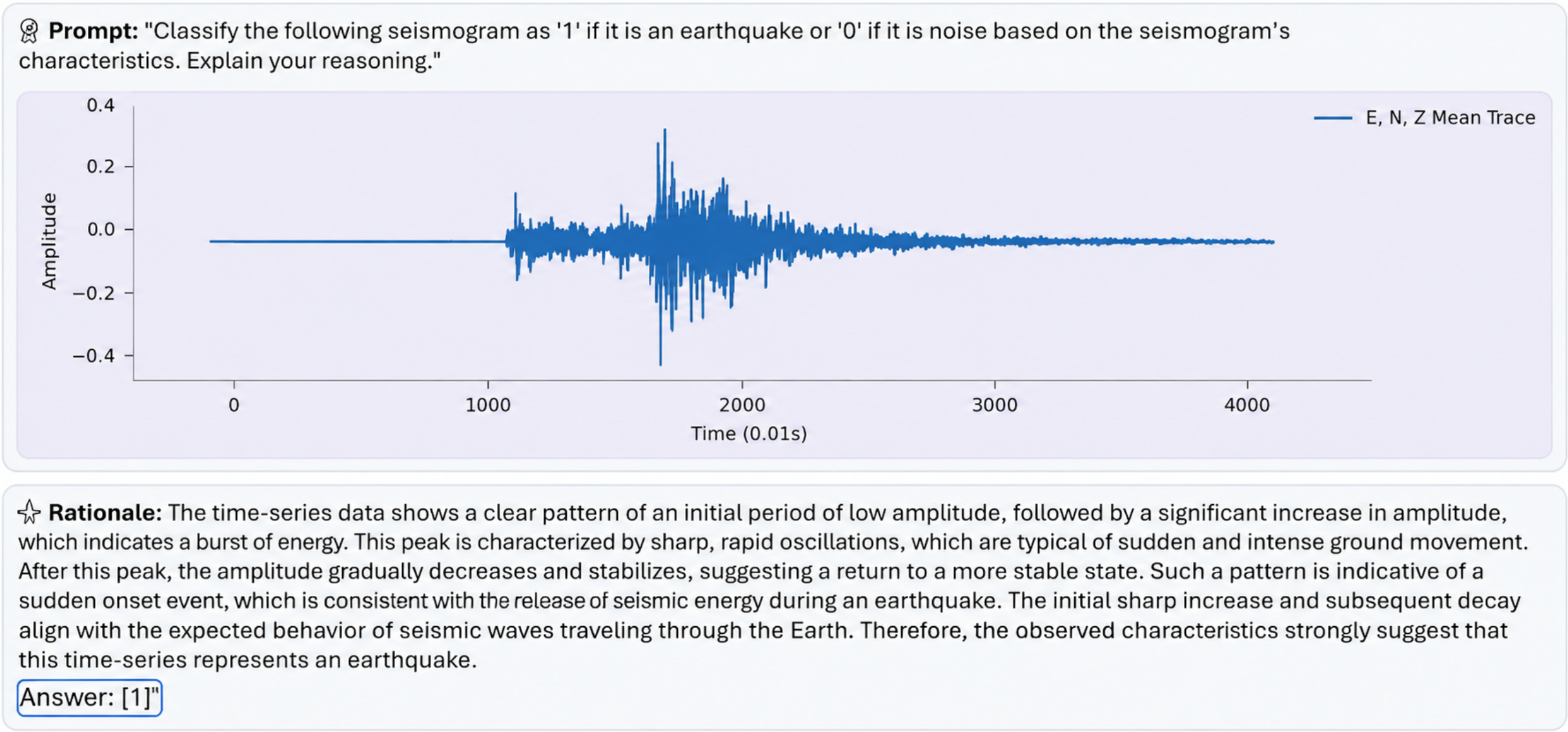

Figure 8. Example of multimodal Chain-of-Thought (CoT) reasoning for earthquake-versus-noise classification. **Top:** The natural language task prompt (Tpre and Tpost) alongside a visual plot of the mean three-component (E, N, Z) waveform trace (shown for reader visualization only; the model ingests the patched numerical 3-component time-series embeddings Zi interleaved with statistical metadata tokens Tdesc,i as defined in Equation 3, not an image). **Bottom:** The model's autoregressive text output, which first generates a step-by-step physical rationale describing the signal onset, amplitude burst, and coda decay before outputting the final binary classification (Answer: [1] for earthquake).

A primary constraint of this model involved the maximum time-series length supported by OpenTSLM. To better understand how language models process extended seismic events or high-resolution waveform features, future research should investigate larger temporal windows using increased sampling rates or longer recording durations. Such advancements could facilitate the use of high-resolution sensors, including fiber optic cables. Finally, the integrated encoding of text metadata and time-series data significantly increases accessibility for users without specialized seismological training. By enabling conversational interaction with geophysical datasets, prompting capabilities can streamline the routine processing and analysis of seismic information.

In a real-world operational setting, this architecture could serve as an advanced "human-in-the-loop" assistant. Rather than autonomously publishing unverified catalogs, the LLM could continuously monitor data streams, flag anomalous signals, and generate a Chain-of-Thought rationale for its picks. Analysts could then rapidly review the LLM's natural language reasoning, drastically accelerating the verification process for complex or overlapping regional sequences. Moreover, this enables efficient knowledge updating of the model through few-shot learning.

Beyond binary event classification, a natural extension of this framework is interactive, prompt-driven phase picking and multi-station localization. While our current architecture routes arrival-time, magnitude, and distance predictions through a dedicated MLP regression head to preserve floating-point precision, coupling the regression head with simultaneous CoT text generation would allow analysts to query the model conversationally across tasks—for example, asking the assistant to pick P- and S-wave arrivals while explaining the signal-to-noise quality, onset impulsiveness (impulsive vs. emergent), or polarity of each pick, and subsequently aggregating multi-station token streams for end-to-end conversational hypocenter inversion.

# Conclusion

This study successfully demonstrates the adaptation of OpenTSLM to the geosciences, proving that Large Language Models can natively ingest, process, and reason over continuous seismic time-series data. By treating 3-component seismograms as multimodal language tokens, our model achieved a 99.8% classification accuracy for event detection and highly precise temporal predictions, including a P-wave arrival Mean Absolute Error of just 0.067 seconds.

Crucially, we showed that leveraging the Chain-of-Thought reasoning capabilities inherent to the LLaMa 3.2 1B backbone reduced misclassification errors by 52.2%. This interpretability addresses the "black box" problem prevalent in deep learning seismology, providing human-readable rationales for complex waveform features. While current sequence-length limitations restrict the maximum waveform duration, the high precision achieved across both regression and classification tasks highlights the immense potential of text-based foundation models. Ultimately, this approach paves the way for interactive, conversational AI assistants capable of democratizing complex geophysical analysis and streamlining operational monitoring.

# Acknowledgements

We are grateful to Jerry Mitrovica for discussions and computational support. We thank the reviewers for their constructive comments and suggestions, which significantly improved the quality of this manuscript. S.E.B. and S.M.M. were supported by NSF Award 2425714 and the Harvard University William F. Milton Fund.

# Author Contributions Statement

- **Conceptualization:** S.E.B., J.L., S.M.M.
- **Methodology:** S.E.B.
- **Software:** S.E.B.
- **Validation:** S.E.B., S.M.M.
- **Formal Analysis:** S.E.B.
- **Investigation:** S.E.B.
- **Resources:** S.M.M.
- **Data Curation:** N/A
- **Writing – Original Draft:** S.E.B., S.M.M.
- **Writing – Review & Editing:** S.E.B., J.L., S.M.M.
- **Visualization:** S.E.B.
- **Supervision:** S.M.M.

# Data and Code Availability

The Stanford Earthquake Dataset (STEAD) used during training is publicly available via the Stanford University repository (https://doi.org/10.1109/ACCESS.2019.2947848). Waveforms for the 2026 California earthquakes were retrieved from the Northern California Earthquake Data Center (NCEDC) and Southern California Earthquake Data Center (SCEDC) open APIs. The OpenTSLM model weights, tokenization scripts, and configurations developed in this study are hosted publicly on HuggingFace at the Chatting With The Earth collection, and the complete PyTorch training code is available on GitHub under an MIT license at the eq_tslm repository.

# Competing Interests

The authors declare that they have no competing interests, financial or otherwise, that could have influenced the work presented in this manuscript.